# Few-Shot and Class-Agnostic Object Counting: A Mechanism-Driven Survey toward Reliable Open-World Numerical Perception

Gang Lyu[a,d,*], Kai Jiang[b,d], Qiang Chen[c,d]

[a] School of Electronic Information Engineering, Suzhou University of Technology, Changshu 215500, Jiangsu, China. E-mail: lvgang@szut.edu.cn

[b] School of Internet of Things Engineering, Wuxi Taihu University, Wuxi 214064, Jiangsu, China. E-mail: jack126218@gmail.com

[c] School of Intelligent Management, Suzhou Industrial Park Institute of Services Outsourcing, Suzhou 215123, Jiangsu, China. E-mail: chenq@siso.edu.cn

[d] Joint Laboratory for Intelligent Analysis of Medical Microscopic Images (JL-IAMMI), Suzhou 215500, Jiangsu, China

* Corresponding author: Gang Lyu; E-mail: lvgang@szut.edu.cn; ORCID: 0000-0002-8734-4812

# Abstract

Few-shot object counting (FSOC) and class-agnostic counting (CAC) aim to enumerate arbitrary or previously unseen categories from visual exemplars, language, multimodal cues, or implicit reference-less evidence. Architecture names and guidance modality alone do not explain how these systems count: the decisive differences lie in how target identity is represented, how it interacts with the query image, where object multiplicity is encoded, and how countable evidence is aggregated or verified. This review develops a two-axis framework that separates target-guidance form from dominant computational mechanism and organizes representative methods into four families: correspondence-driven conditioning; global relational and query-based reasoning; object-centric localization and verification; and semantic grounding with multimodal fusion. Across these families, we analyze a common target-to-count chain from guidance encoding to target representation, interaction, multiplicity-preserving evidence, and numerical decoding. This mechanism-level view exposes distinct bottlenecks, including support contamination and prototype drift, global distractor propagation, proposal and instance-separation errors, and the semantic-enumeration gap. Published MAE/RMSE results are interpreted as protocol-conditioned evidence rather than a universal leaderboard. Reliability and computational claims are likewise separated by evidence type, with source-reported robustness and efficiency information documented in the Supplementary Material. We conclude with mechanism-derived requirements for uncertainty, auditability, selective verification, and controlled failure in open-world numerical perception.

# Keywords

# 1 Introduction

## 1.1 Motivation and scope

Conventional object-counting research, particularly class-specific crowd counting and density estimation [1,2], has advanced through density-map regression [3,4], fully convolutional count maps [5], and point-supervised learning [6]. Such systems usually assume a predefined target class and category-specific training data, which becomes restrictive when targets change after deployment or annotations are scarce.

FSOC and early CAC relax these assumptions by using limited visual target information to count arbitrary or unseen categories [7,8]. Recent variants extend target specification to language and prompt-based guidance [9,10], object-centric grounding [11], diffusion-assisted priors [12], and multimodal open-world counting [13].

The resulting field is difficult to organize by architecture name or input modality alone. The same exemplar can serve as a matching template [7,8], an adaptive prototype [14], a signal for global interaction [15,16], or an object-level prompt [11,13], while text-guided systems may produce dense count evidence or localized instances [9,10]. A more informative distinction is therefore how target information is computationally transformed into evidence that preserves object multiplicity.

Quantitative comparability is likewise protocol-dependent (Section 4.1), while open-world operation creates mechanism-specific reliability risks such as support contamination, prototype drift, distractor propagation, instance-separation failure, and ambiguous semantic guidance. We therefore interpret performance and reliability through the computation that generates count evidence rather than as a universal ranking.

These observations motivate the central question:

**How do FSOC/CAC models transform limited or flexible target information into countable visual evidence, and where do those transformations fail?**

We address it by separating target-guidance form from dominant computational mechanism, interpreting reported performance in its protocol context, and linking mechanism assumptions to characteristic failures and deployment requirements.

## 1.2 Terminology and relation to existing surveys

We use few-shot object counting (FSOC) for inference from limited task-specific visual information, typically annotated exemplars, as popularized by FSC-147 and Learning to Count Everything [8]. Class-agnostic counting (CAC) is the broader setting in which systems generalize across arbitrary or unseen categories and may use visual exemplars, language, hybrid cues, or implicit target discovery across few-shot and zero-shot regimes [7]. Zero-shot and reference-less are not synonymous: a model may receive no manual exemplar yet still infer a target from repetition, proposals, or semantic priors.

Accordingly, we distinguish four target-guidance forms: visual-exemplar, text, hybrid visual-language, and implicit/reference-less guidance. This interface axis is deliberately separated from the computational taxonomy in Section 3.

Earlier surveys emphasize class-specific crowd counting and density estimation [1,2], while broader object-counting reviews only partly cover the rapidly developing FSOC/CAC literature [17]. Most directly, Ciampi et al. [18] organize CAC around reference-based, reference-less, and open-world text-guided paradigms and summarize architectures, benchmarks, and challenges. Our review is complementary: it asks not only how the target is specified, but how that specification is transformed into countable evidence.

The first question defines the target-guidance axis; the second defines the computational-mechanism axis. Section 3 therefore groups methods by dominant computation: correspondence-driven conditioning, global relational/query-based reasoning, object-centric localization/verification, and semantic grounding/multimodal fusion. These are functional categories rather than architecture labels: a Transformer or foundation model can play different roles, and hybrid systems such as CountGD [13] can accept different guidance forms without changing their principal counting mechanism.

This separation supports the rest of the review: methods are compared by target representation, target-image interaction, supervision, output representation, adaptation, capability, vulnerability, and computational cost; quantitative evidence is interpreted in that context rather than as a universal ranking.

Table 1 positions this mechanism-centered, two-axis analysis relative to representative counting surveys.

*Table 1. Positioning of this review relative to existing surveys of visual and class-agnostic counting.*

| Work | Main scope | Taxonomy / analytical basis | Distinctive contribution |
| --- | --- | --- | --- |
| Sindagi and Patel [2] | Crowd counting and density estimation | CNN-based architectures for class-specific crowd counting | Early systematic synthesis of CNN-based single-image crowd counting and density estimation |
| Fan et al. [1] | Crowd counting and density estimation | Crowd-counting architectures, density estimation, and learning | Updated review of deep crowd-counting methods, datasets, losses, and density-estimation techniques |
| D’Alessandro et al. [17] | General object counting | Broad counting formulations and methodological categories | Provides a broad view of object-counting methods and challenges, but does not develop a dedicated mechanism-level FSOC/CAC taxonomy |
| Ciampi et al. [18] | Class-agnostic counting | **Target-guidance form**: reference-based, reference-less, text-guided | Comprehensive guidance-centered CAC survey covering benchmarks, semantic specification, and computational considerations |
| **This review** | Few-shot and class-agnostic object counting | **Two-axis framework**: dominant computational mechanism × target-guidance form | **Mechanism-level synthesis linking target representation and interaction, counting/output representation, quantitative evidence, mechanism-dependent failure modes, robustness considerations, and deployment implications** |

The contribution is therefore an analytical link from target specification to grounding, count evidence, failure modes, and deployment, rather than a new label for existing guidance regimes.

### 1.3 Review methodology and literature selection

This article is a structured narrative review rather than a bibliometric meta-analysis or PRISMA-style systematic review. The corpus was assembled through July 2026 using Web of Science Core Collection, Google Scholar, SpringerLink, and EBSCO, with OpenAlex used primarily for metadata verification, version control, and deduplication. Forward/backward citation tracing and benchmark-anchor searches complemented database queries. Core studies address generalized or unseen-category counting or report count-level evaluation under such settings; class-specific counting without a generalized objective was excluded from the core corpus, while generic detectors, segmenters, and foundation models were retained as supporting literature unless adapted or evaluated for counting. Complete database-level queries, screening criteria, version-selection rules, and the limits of the preserved screening counts are documented in Supplementary Section S1.

### 1.4 Contributions and organization

The review contributes: (1) a two-axis framework separating target guidance from dominant counting mechanism; (2) a common target-to-count computational chain that exposes where target identity and multiplicity are represented; (3) mechanism-level analysis of error propagation, supervision, output representation, and protocol-conditioned quantitative evidence; and (4) a source-audited synthesis of robustness, computational reporting, uncertainty, auditability, and deployment constraints.

Section 2 defines the task and evaluation context; Section 3 develops the mechanism taxonomy and target-to-count analysis; Section 4 interprets quantitative and computational evidence; Section 5 traces mechanism-linked reliability failures; Section 6 distills deployment implications and research priorities; Section 7 concludes. Supplementary Sections S1-S4 provide the detailed search record, source-reported robustness evidence, computational reporting audit, and application-specific deployment table.

# 2 Problem formulation and evaluation context

## 2.1 FSOC/CAC formulation and target-guidance forms

FSOC/CAC can be formulated as a conditional visual counting problem. Let the query image be $I_{\mathrm{q}} \in \mathrm{R}^{H \times W \times 3}$, where $H$ and $W$ denote image height and width. The model receives, explicitly or implicitly, information specifying which object instances should contribute to the predicted count.

In the classical visual-exemplar setting, the target is specified using $K_{\mathrm{e}}$ support regions selected from the query image or provided as cropped target examples. Let $b_k$ denote the bounding region of the $k$-th exemplar and $e_k$ the corresponding support crop. The visual guidance set can be represented as

$$\varepsilon = \left\{ e_k = \mathrm{Crop}(I_{\mathrm{q}}, b_k) \right\}_{k=1}^{K_{\mathrm{e}}} \tag{1}$$

The formulation can be generalized by denoting the target-guidance signal as $G$. Under visual-exemplar guidance, $G = \varepsilon$. Under text guidance, $G$ is a category name, phrase, or referring expression. Under hybrid visual–language guidance, $G$ contains both visual exemplars and textual constraints. Under implicit or reference-less guidance, no manually supplied target reference is required; instead, the effective target-guidance signal is inferred internally from cues such as repetition, saliency, objectness, proposals, or latent target hypotheses. A general target-conditioned counting model can therefore be expressed as:

$$\hat{y} = F_{\theta}(I_{\mathrm{q}}, G) \tag{2}$$

where $F_{\theta}$ denotes the counting model and $\hat{y}$ denotes its output representation. Importantly, $\hat{y}$ is deliberately not restricted to a density map. Depending on the computational mechanism, it may be a density or response field, a set of points or object centers, bounding boxes, object queries, segmentation masks, a scalar count, or a combination of several output forms.

For density-based models, let $\hat{D}(p)$ denote the predicted density at spatial position $p$ over image domain $\Omega$. The predicted total count is obtained by integrating or discretely summing the density:

$$\hat{c} = \sum_{p \in \Omega} \hat{D}(p) \tag{3}$$

Object-centric systems instead derive the count from valid detections, localized instances, or verified candidates, while hybrid architectures may combine continuous and discrete evidence. The shared objective is therefore the transformation of a target specification into a numerically faithful estimate of target multiplicity.

This distinction underpins Section 3: the guidance variable describes how the target is specified, whereas the model determines how it is grounded and counted. Identical guidance can therefore invoke different mechanisms, and changing guidance need not change the dominant mechanism.

The two most widely reported count-level evaluation metrics are mean absolute error (MAE) and root mean squared error (RMSE). Given $N$ evaluation images with ground-truth counts $c_i$ and predictions $\hat{c}_i$, MAE is defined as:

$$\text{MAE} = \frac{1}{N}\sum_{i=1}^{N} |\hat{c}_i - c_i| \tag{4}$$

RMSE is defined as:

$$\text{RMSE} = \sqrt{\frac{1}{N}\sum_{i=1}^{N} (\hat{c}_i - c_i)^2} \tag{5}$$

MAE measures average absolute error, whereas RMSE emphasizes severe miscounts. Neither identifies whether error arose from support mismatch, false positives, missed/merged instances, or semantic ambiguity; object-level localization or segmentation measures can provide complementary evidence.

Fig. 1 summarizes the formulation: a query image and target guidance are processed by a target-conditioned mechanism that produces density, point, detection, query, mask, or hybrid evidence before estimating multiplicity.

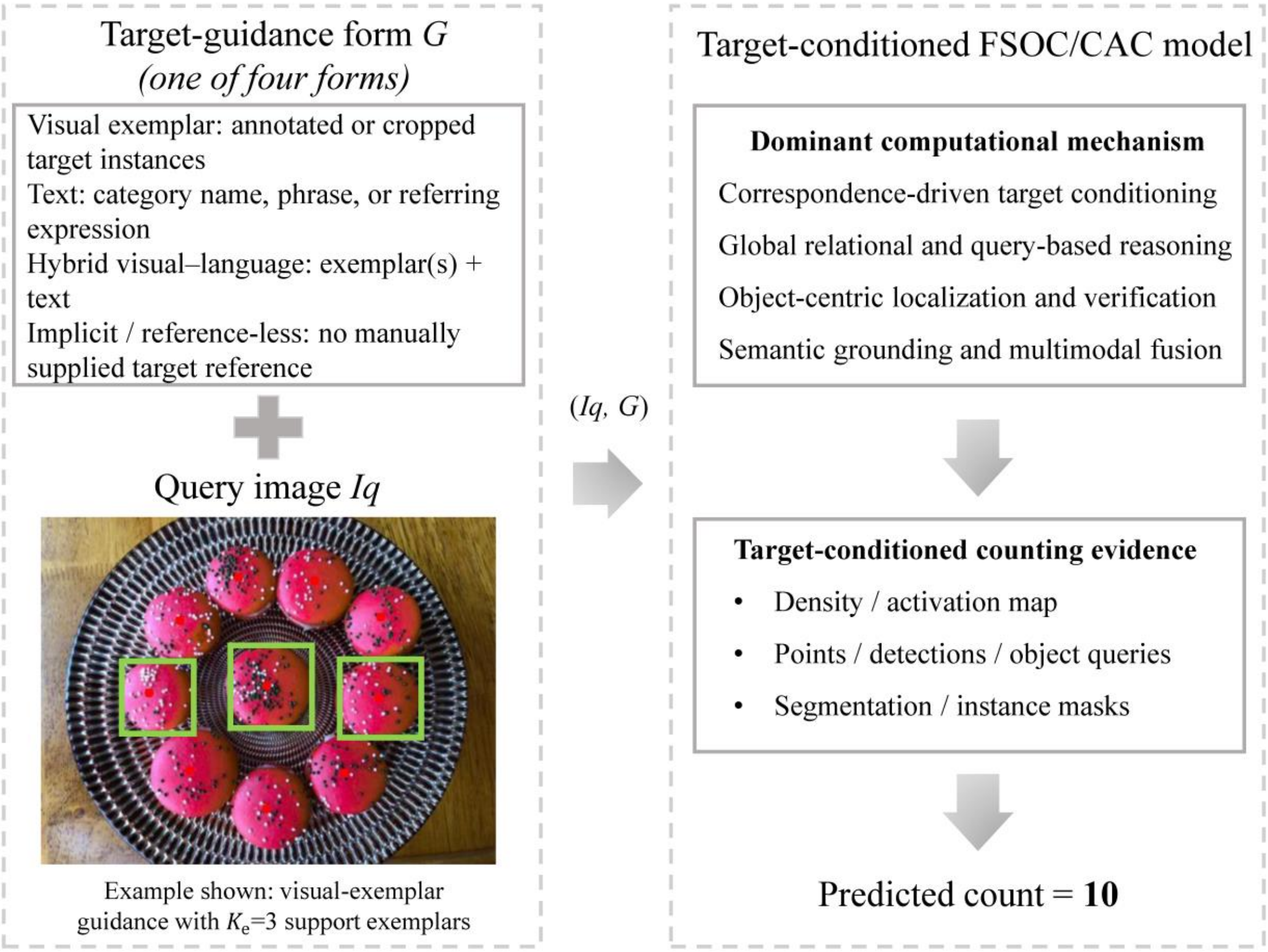

*Fig. 1. General formulation of FSOC/CAC under different target-guidance forms and computational mechanisms. The example image is from the FSC-147 dataset [8]; the schematic layout was created by the authors.*

### 2.2 Benchmarks, metrics, and protocol heterogeneity

FSC-147 remains the principal shared benchmark for FSOC/CAC [8], but it supports heterogeneous regimes: studies vary in exemplar number and selection, reference-less or text guidance, backbone, pretraining, resolution, density construction, augmentation, output representation, and test-time adaptation. Benchmark identity should therefore be separated from evaluation protocol.

CARPK is commonly used to evaluate cross-dataset generalization in drone-view vehicle counting [19], while FSCD-147 adds localization-oriented evaluation [20]. ShanghaiTech and NWPU-Crowd probe density and scale but are not generalized target-conditioned benchmarks [21,22]. Results using vision-language, diffusion, detector, or segmentation components [9,11–13,23] should therefore be reported with guidance, output form, pretraining, and inference procedure.

### 2.3 Perceptual principles as an interpretive lens

Perceptual concepts are used here only as an interpretive lens, not as a claim that FSOC/CAC architectures reproduce human numerical cognition. Work on numerical cognition and object representation motivates three useful questions about reliable enumeration [24–29].

First, object individuation requires distinct target instances rather than target-like texture, especially under crowding and occlusion [30–34]. Second, local target specificity must be reconciled with image-wide aggregation: broader interaction improves coverage but can propagate distractors. Third, target representations should remain stable across scale, viewpoint, illumination, and background variation [35]. Semantic guidance adds a related distinction between conceptual relevance and numerical faithfulness: grounding the requested class does not itself ensure that every instance is enumerated.

Table 2 maps these principles to recurrent mechanism failures and evaluation implications. Across families, reliability reduces to three checks: was the intended target grounded, was its multiplicity represented faithfully, and was that evidence converted into a faithful count?

*Table 2. Perceptual principles and their mechanistic implications for FSOC/CAC*

| Perceptual principle | FSOC/CAC failure pattern | Mechanistic implication | Evaluation implication | Representative FSOC/CAC links |
| --- | --- | --- | --- | --- |
| **Local–global count evidence integration** | Local target responses may be individually plausible but fail to preserve image-level quantity structure, particularly under dense repetition or scale variation | Combine local target conditioning with image-wide evidence aggregation, multi-scale interaction, or global relational reasoning | Stratify performance by count range, density, and scale; examine whether local activation remains numerically consistent at high counts | CounTR [16], CSTrans [15], GECO2 [36] |
| **Object individuation** | Adjacent or overlapping instances may merge; repetitive background structures or visually similar objects may be counted as valid targets | Introduce explicit localization, foreground–background separation, candidate verification, object queries, or segmentation-assisted instance decomposition | Evaluate localization/detection quality, false-positive composition, crowding/occlusion behavior, and instance-separation errors in addition to total count | CREAM [37], PseCo [11], DAVE [38], GeCo [39] |
| **Stable target representation** | Support–query matching may overfit background context, texture, scale, viewpoint, or atypical exemplar appearance | Purify support foreground, preserve geometry and shape, learn discriminative correspondence, or adapt target prototypes using query evidence | Examine support selection, crop/background perturbation, scale/viewpoint change, and possible prototype drift | BMNet/BMNet+ [40], SAFECount [41], CREAM [37], LOCA [14] |
| **Semantic grounding and count faithfulness** | A model may ground the requested concept correctly while producing semantically plausible but numerically incorrect activation; multimodal cues may also conflict | Couple semantic grounding with localized visual evidence, object verification, or count-specific aggregation; explicitly model relations between text and visual exemplars | Evaluate prompt ambiguity, referring expressions, semantic distractors, multimodal agreement/conflict, and numerical faithfulness | CLIP-Count [9], CountGD [13], text-guided/open-world methods [10,42–44] |

# 3 Mechanism-driven taxonomy of FSOC/CAC

FSOC/CAC has progressed from exemplar-query correlation toward adaptive target representations, global relational reasoning, explicit instance localization, and vision-language grounding. Because identical guidance can drive different computations, and similar mechanisms can accept different guidance, we organize the literature along two complementary axes.

## 3.1 Two-axis taxonomy: computational mechanism and target guidance

### 3.1.1 Primary axis: dominant computational mechanism

The primary axis asks where target identity is injected and where multiplicity becomes explicit. Across families, we use a common computational chain: target specification $G$ → target representation $z$ → target-image interaction → countable evidence → aggregation/decoding → $\hat{c}$. Correspondence methods form local similarity-conditioned responses; global relational methods redistribute target-conditioned evidence through scene-wide token or query interaction; object-centric methods instantiate and verify candidate instances; and semantic/multimodal methods first ground the intended concept before converting semantic compatibility into spatial or instance evidence. A family is therefore defined by the operation that most directly creates or validates countable evidence, not by the name of its backbone.

Architecture names are not taxonomic criteria. A Transformer can implement local matching, global relational aggregation, dense object queries, or multimodal fusion, while a foundation model may contribute features, proposals, segmentation, or semantic grounding. Classification follows the computational role that produces target-specific count evidence. This avoids equating architectural capacity with a counting mechanism and makes hybrid systems comparable at the level of information flow.

For hybrid systems, we identify the dominant mechanism as the stage that most directly forms or validates target-specific multiplicity. Auxiliary modules that primarily provide features, proposals, masks, or semantic priors remain secondary in the mechanism profile. When several mechanisms operate sequentially, we retain those secondary roles explicitly. CountGD is categorized under semantic grounding and multimodal fusion because multimodal grounding determines the target set before localization [13]; CounTR is placed under global relational reasoning because scene-wide token interaction is its principal counting operation [16]. GECO2 lies near the relational/object-centric boundary: its distinctive contribution is gradual multi-scale dense-query formation, while its decoded output is an instance set [36]. Such boundary cases are analytically useful because they show that output form and dominant interaction need not coincide.

### 3.1.2 Secondary axis: target-guidance form

The secondary axis records target guidance: visual exemplars, text, hybrid visual-language input, or implicit/reference-less cues. Guidance and mechanism are independent: exemplar boxes may drive correlation, adaptation, global attention, or verification, while semantic prompts may yield density fields or instance sets. CountGD illustrates why guidance form should not determine mechanism assignment: its text-only, exemplar-only, and hybrid modes alter the target interface without constituting separate computational families.

Fig. 2 summarizes this two-axis view.

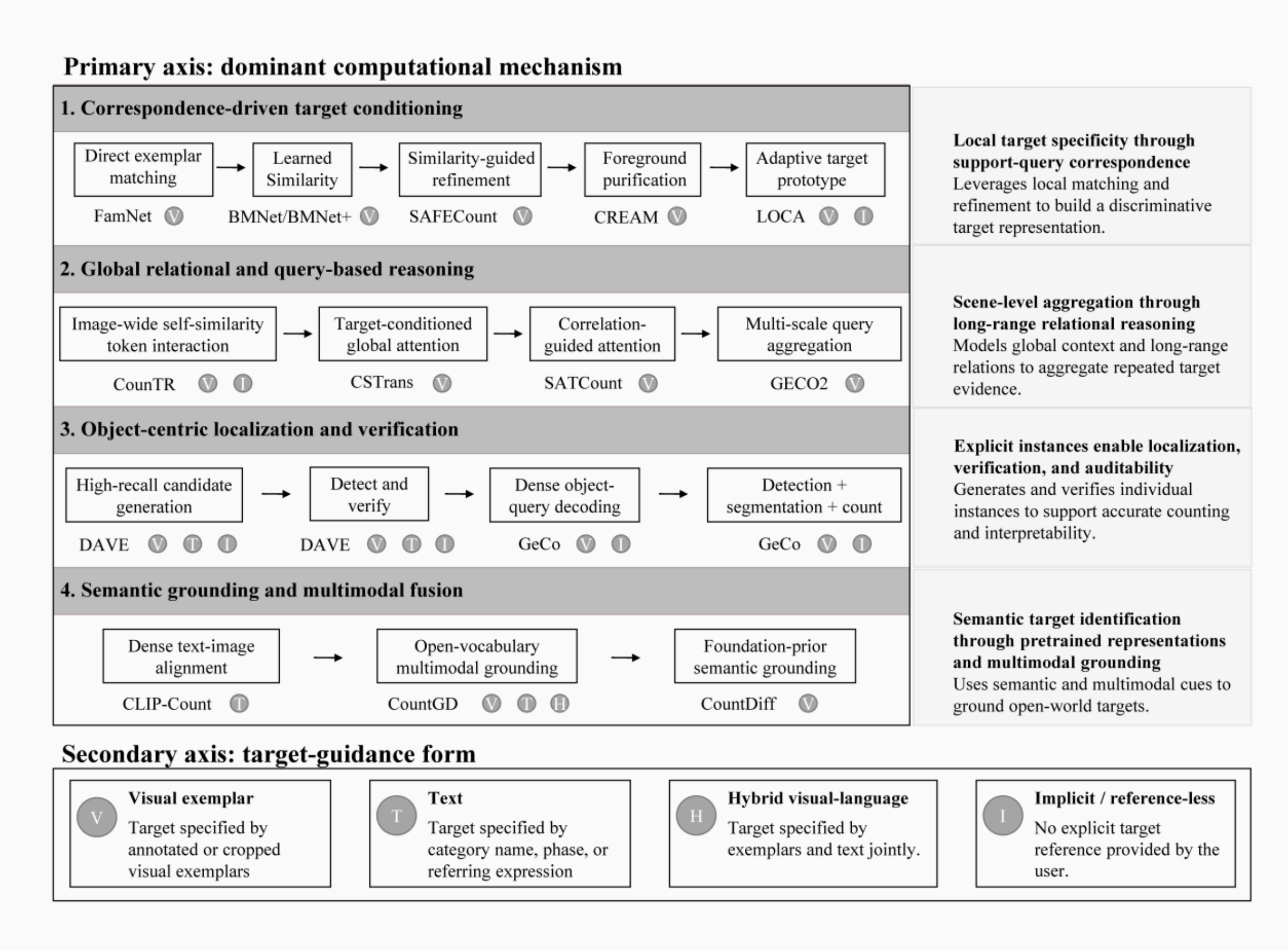

*Fig. 2. Two-axis taxonomy of FSOC/CAC by dominant computational mechanism and target-guidance form.*

### 3.1.3 Mechanism profile for representative methods

To represent hybrids without forcing rigid labels, Table 3 profiles representative methods along target specification → target representation → target-image interaction → supervision → output representation → capability → vulnerability. We use four diagnostic questions throughout the section: what variable carries target identity, what operation transfers that identity to image evidence, where multiplicity is represented, and which upstream error can propagate into the final count. This shifts the comparison from architectural inventory to causal structure in the counting pipeline.

*Table 3. Mechanism-level comparison of representative FSOC/CAC methods.*

| Method | Primary mechanism | Guidance | Target representation | Main interaction | Primary training / supervision signal | Counting / output representation | Principal capability | Characteristic vulnerability |
|---|---|---|---|---|---|---|---|---|
| Learning to Count Everything [8] | Correspondence — exemplar matching | Visual exemplar | Exemplar features | Support–query feature matching | Density-map regression | Density map | Establishes the modern exemplar-conditioned FSOC formulation for unseen categories | Sensitive to exemplar representativeness and visually similar distractors |
| BMNet/BMNet+ [40] | Correspondence — learned similarity | Visual exemplar | Learned support representation | Learned support–query similarity | Density/count supervision with learned matching | Density map | Replaces fixed correlation with a learned class-agnostic similarity relation | Learned similarity remains dependent on support quality and appearance compatibility |
| SAFECount [41] | Correspondence — similarity-guided refinement | Visual exemplar | Support features | Similarity comparison followed by support-guided query feature enhancement | Density-map regression | Density map | Uses similarity as an intermediate control signal to enhance informative query features | Incorrect similarity can reinforce distractors or biased support evidence |
| CREAM [37] | Correspondence — foreground refinement | Visual exemplar | Foreground-refined exemplar features | Cross-exemplar and support–query refinement | Adaptive density-map supervision | Density map | Suppresses support/query background contamination and introduces scale-aware density supervision | Depends on consistent shared foreground information among exemplars |
| LOCA [14] | Correspondence — adaptive prototype | Visual exemplar/ implicit reference-less | Shape- and appearance-aware adaptive prototype | Iterative prototype–query refinement | Density-map supervision with iterative prototype adaptation | Density map | Incorporates exemplar geometry and unlabeled query evidence into an image-adaptive target representation | Incorrect early query evidence can induce prototype drift |
| CounTR [16] | Global relational — self/cross-attention | Visual exemplar/ implicit reference-less | Image and exemplar tokens | Image self-attention and exemplar-conditioned attention | Density-map supervision; self-supervised visual pretraining | Density map | Captures image-wide repetition and long-range exemplar relations | Global self-similarity may also emphasize repetitive background or non-target structures |
| CSTrans [15] | Global relational — correlation-guided attention | Visual exemplar | Exemplar-conditioned correlation evidence | Correlation-guided self-activation and Transformer reasoning | Density-map supervision | Density map | Uses target correlation to constrain global attention and retain target specificity | Incorrect correlation priors can still bias global attention toward distractors |
| DAVE [38] | Object-centric — detect and verify | Visual exemplar/ text / implicit reference-less | Candidate object instances | High-recall detection followed by appearance-based verification | Density/localization learning plus candidate verification | Verified detections + corrected density/count | Explicitly separates candidate recall from false-positive rejection and provides inspectable object locations | Missed candidates cannot be recovered; verification may fail when target appearance is highly variable |
| GeCo [39] | Object-centric — dense object-query reasoning | Visual exemplar/ implicit reference-less | Generalized prototypes and dense object queries | Image-wide prototype generalization followed by dense query decoding | Direct dense-detection counting loss | Detection + segmentation + count | Unifies dense localization, segmentation, and counting while avoiding Gaussian-center surrogate supervision | Explicit instance separation remains difficult under extreme crowding or severe overlap |
| PseCo [11] | Object-centric — proposal/segmentation-assisted verification | Visual/ point-derived cues | Candidate coordinates and segmented instances | Coordinate-guided segmentation followed by pretrained-feature verification | Point/segment/count-oriented supervision and pretrained foundation features | Points / segments / count | Uses segmentation and pretrained visual/vision–language features to decompose and verify | Segmentation errors and missed small objects propagate to the final count |

| Method | Primary mechanism | Guidance | Target representation | Main interaction | Primary training / supervision signal | Counting / output representation | Principal capability | Characteristic vulnerability |
| --- | --- | --- | --- | --- | --- | --- | --- | --- |
| | | | | | | | candidate objects | |
| CLIP-Count [9] | Semantic grounding — dense vision–language alignment | Text | Text embedding | Hierarchical patch–text interaction | Density-map regression + patch–text contrastive learning | Density map | Introduces end-to-end text-guided zero-shot counting through localized semantic alignment | Semantic relevance does not guarantee accurate multiplicity; prompt ambiguity can produce diffuse activation |
| CountGD [13] | Semantic grounding and multimodal fusion — open-vocabulary fusion | Text / visual exemplar / hybrid | Multimodal target tokens | Text–exemplar self-attention followed by image cross-attention | Open-vocabulary detector pretraining + counting-specific adaptation/fine-tuning | Localized detections / confidence scores + enumerated count | Unifies text-only, exemplar-only, and joint visual–language target specification in one grounding mechanism | Text–exemplar conflict, ambiguous prompts, or dense small instances can undermine count faithfulness |

Mechanism labels denote the dominant counting computation. Reference-less and training-free variants are additionally profiled in Table 5, including whether they are native counters or adapted detection/segmentation/grounding/foundation pipelines.

## 3.2 Correspondence-driven target conditioning

Correspondence-driven counting treats target identity as a support-derived representation and multiplicity as an accumulation of local target responses. Let $q_i$ denote the query feature at location $i$. A generic pipeline computes $s_i = sim(q_i, z)$, forms $h_i = \Phi(q_i, s_i)$, and converts $h_i$ to density or response $d_i$, with $\hat{c}$ obtained by aggregating $d_i$. The central assumption is that a target representation can support spatially additive evidence. Consequently, contamination or bias in $z$ is an upstream error: it changes many $s_i$ simultaneously and can induce a coherent but globally wrong density field [8,40,41].

### 3.2.1 From fixed exemplar matching to learned correspondence

Learning to Count Everything established the modern FSC-147 exemplar-conditioned pipeline in which support appearance is matched against query features [8]. BMNet/BMNet+ learns the support-query similarity relation rather than relying on a fixed correlation [40]. Mechanistically, this transition changes the metric but not the location of the bottleneck: target identity is still compressed into support-derived evidence before multiplicity is accumulated. Atypical supports therefore affect recall across all target instances, while visually similar distractors can receive systematically positive mass.

### 3.2.2 Similarity-guided feature enhancement: SAFECount

SAFECount moves similarity from a terminal matching score to a control signal for feature enhancement [41]. If $s_i$ is reliable, support-guided modulation sharpens target/background separation before regression; if $s_i$ is biased, the same modulation can amplify the error because the query representation itself is changed. The mechanism therefore trades a weakly coupled matching error for a stronger but potentially more consequential conditioning operation.

### 3.2.3 Foreground purification and density supervision: CREAM

CREAM intervenes one stage earlier by refining the exemplar representation itself and one stage later by changing the density supervision [37]. Cross-exemplar refinement seeks shared foreground evidence and suppresses support/query background, reducing contamination of z before matching; scale-adaptive density targets alter how multiplicity is encoded during learning. Its reported failure cases also illustrate a general limitation of foreground purification: object parts that are visually inconsistent with the shared prototype can be suppressed together with true background.

### 3.2.4 Adaptive target representations: LOCA

LOCA makes the target representation query-adaptive rather than fixed [14]. This relates to broader adaptation and few-shot feature aggregation [45,46]. In abstract form, $z^{t+1} = U(z^t, \{q_i\}, \{{s_i}^t\})$: current target evidence is updated using query features and previous matches. This feedback loop can absorb intra-class variation and recover targets poorly represented by the initial exemplars, but it also changes the failure mode. False early matches no longer remain local; they can alter $z$ and influence later matches, creating prototype drift. Adaptation therefore exchanges static support bias for a stability problem in iterative target estimation.

### 3.2.5 Mechanistic synthesis

Across this family, error can be separated into target-representation error, correspondence error, and evidence-calibration error. Fixed support representations localize the first error in $z$; feature enhancement changes how similarity controls query features; foreground purification attempts to reduce $z$-error before matching; and adaptation feeds query evidence back into $z$. These operations progressively broaden target coverage but also increase coupling between early decisions and later evidence. Multiplicity remains implicit as density or response mass, so even a visually plausible correspondence field can integrate to an incorrect count if instance evidence is over- or under-represented.

## 3.3 Global relational and query-based reasoning

Global relational methods move the bottleneck from local matching toward evidence propagation. For target-conditioned queries $Q$, image keys/values $K$, $V$, attention has the generic form $\mathrm{softmax}(\frac{QK^{\mathrm{T}}}{\sqrt{d_k}})V$, where $d_k$ is the key dimension. This operation redistributes information; it is not itself a counting rule. Count specificity depends on how target information enters $Q, K, V$ and how the relational representation is decoded into density, queries, or instances. The mechanism therefore gains long-range coverage at the cost of coupling distant regions: a local false activation can influence evidence elsewhere in the scene.

### 3.3.1 CounTR: attention as global counting prior

CounTR uses image self-attention to model scene-wide repetition and exemplar-conditioned interaction to inject target specificity [16]. The useful prior is not merely ‘global context’ but repeated structure under a target condition. This helps when instances are separated spatially or vary in local context, yet repetitive non-target texture can acquire similar relational support. The relevant failure is therefore false-evidence propagation through a large interaction field, not a generic limitation of Transformers [47-50].

### 3.3.2 Correlation-guided and scale-aware relational reasoning

CSTrans constrains global interaction with correlation-guided self-activation [15], illustrating a general strategy: use local target evidence as a gate on global propagation. GECO2 instead constructs scale-specific exemplar-conditioned dense queries and gradually aggregates them across resolutions [36], while SATCount emphasizes scale-aware interaction [51]. These designs differ in output, but share the requirement that target specificity survive as the interaction field expands. Multi-scale query construction reduces dependence on ad-hoc upscaling, yet it still relies on correct exemplar-to-scale association; correlation gating suppresses global distractors, yet inherits errors from the correlation prior.

## 3.4 Object-centric localization and verification

Object-centric methods make multiplicity discrete. Let $r_j$ denote a candidate instance and $v_j$ its validity or target-membership score; the predicted count $\hat{c}$ is the number of accepted candidates (or a score-weighted analogue). Count error can therefore be decomposed into missed candidates, false accepted candidates, and merge/split errors. This decomposition is mechanistically important: proposal recall places an upper bound on recoverable instances, verification determines target precision, and instance separation determines whether adjacent objects remain distinct. Explicit outputs improve auditability precisely because the source of numerical error is more observable.

### 3.4.1 DAVE: detect first, verify second

DAVE makes the recall-precision decomposition explicit: it first generates a high-recall detection set and then verifies candidates to reject outliers [38]. The verifier can remove non-target classes that would otherwise inflate counts, but it cannot recover a target never proposed. Candidate generation and verification should therefore be evaluated separately; a single count error can conceal two qualitatively different causes with different remedies.

### 3.4.2 GeCo: unified detection, segmentation, and counting

GeCo replaces Gaussian-centered density supervision with dense object queries and a detection-oriented counting objective [39]. Multiplicity is carried by localized instances rather than integrated mass, which exposes false positives, missed objects, and spatial overlap. The price is that non-maximum suppression, dense-query decoding, and separation of small or overlapping instances become causally tied to count accuracy; a merge is no longer only a localization error but a loss of one unit of multiplicity.

### 3.4.3 Foundation models as object-level tools: PseCo

PseCo illustrates why foundation-model use should be classified by function rather than provenance [11]. Pretrained features and segmentation are used to decompose and verify object-level hypotheses; they do not remove the need for a count-specific acceptance rule. Foundation components can improve proposal quality or masks, but their errors enter the same object-centric chain of proposal recall, verification precision, and instance separation.

## 3.5 Semantic grounding and multimodal fusion

Semantic-grounding methods separate conceptual target specification from visual enumeration. A semantic compatibility score answers whether a region is compatible with the text or multimodal target; it does not state how many distinct target instances occupy that region. Reliable counting therefore requires a second transformation from semantic relevance to multiplicity-preserving spatial or instance evidence. The central bottleneck is the semantic-enumeration gap: correct concept grounding is necessary but not sufficient for a faithful number.

### 3.5.1 CLIP-Count: dense text–image alignment for counting

CLIP-Count turns CLIP-style text-image alignment into dense, count-specific evidence through patch-text contrast and hierarchical interaction [9,52]. Its mechanism shows why a global image-text similarity is insufficient: counting needs spatially distributed evidence that can be integrated without collapsing repeated instances. Diffuse semantic activation, semantically related distractors, or unresolved adjacent objects can therefore remain numerically wrong even when the prompt is recognized correctly.

### 3.5.2 CountGD: multimodal target grounding

CountGD repurposes open-vocabulary grounding for text-only, exemplar-only, and hybrid counting [13]. Multimodal fusion is not merely an interface convenience: it defines the target set before enumeration. The source paper reports cases in which text and exemplars reinforce one another and cases in which one restricts the other. Thus disagreement between modalities is an upstream target-definition problem; the system can be internally consistent yet count the wrong subset if the effective target semantics are not what the user intended.

### 3.5.3 Other semantic-grounding mechanisms

Related work broadens the same mechanism space: CounTX studies text-specified counting [42], GroundingREC uses referring expressions [43], TFPOC explores training-free prompt conditioning [44], CountDiff injects diffusion-derived target priors [12], and unified prompt-based counting studies prompt-conditioned fixed points [10]. Their common requirement is a multiplicity-preserving bridge between semantic compatibility and enumeration. Semantic priors may improve what-to-count selection, but numerical faithfulness still depends on how repeated instances are spatially resolved and aggregated.

## 3.6 Cross-family comparison and representative technical profiles

The most informative cross-family question is where multiplicity lives. In correspondence systems it is usually density or response mass; in global relational systems it is distributed across target-conditioned tokens or queries before decoding; in object-centric systems it is the cardinality of verified instance hypotheses; in semantic/multimodal systems it emerges only after grounded relevance is converted into one of those count-specific representations. The mechanism determines which errors are visible: density errors are continuous and hard to decompose, query/attention errors concern propagation and capacity, instance errors can be split into recall/precision/separation, and semantic errors can precede enumeration entirely.

A second cross-family principle is to keep target identity and multiplicity conceptually separable. Failures arise when a target score is treated as a proxy for object number, when global aggregation erases instance boundaries, or when discrete candidate limits/merging lose multiplicity. Hybrid mechanisms are most useful when they hand off explicit evidence between stages—for example semantic grounding to object verification or local correspondence to global aggregation—because the location of failure remains diagnosable.

Fig. 3 summarizes the migration of the dominant bottleneck from support representation and local correspondence toward relational propagation, explicit instance construction, and semantic target definition. The trend is not a linear replacement sequence: newer systems often combine multiple stages, but reliability still depends on the weakest transformation in the target-to-count chain.

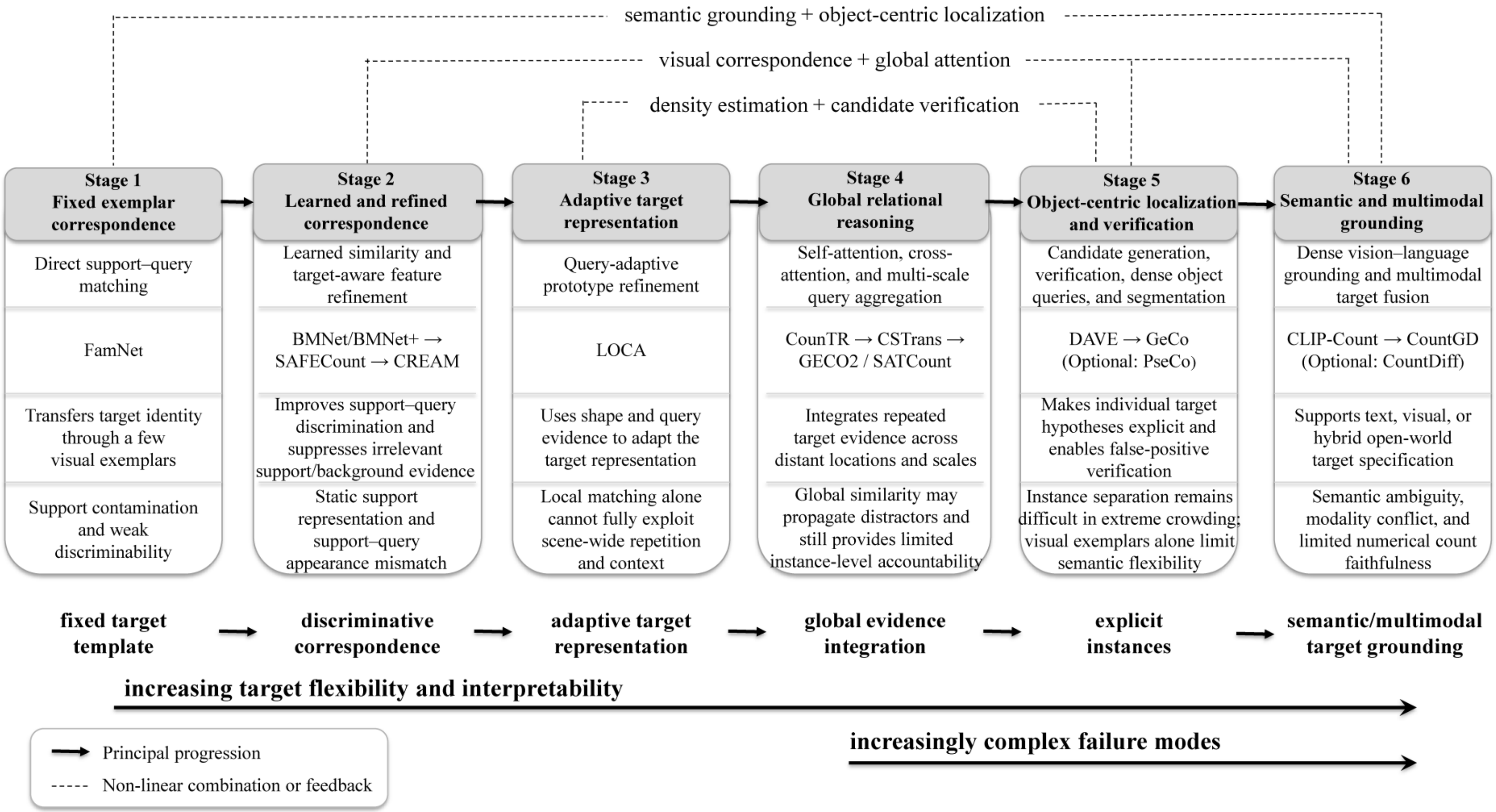

*Fig. 3. Mechanistic evolution and bottleneck transitions in FSOC/CAC.*

### 3.7 Implicit / reference-less counting across mechanism families

Implicit or reference-less counting is a guidance condition rather than a fifth mechanism. It introduces an additional latent-variable problem upstream of counting: the system must infer a target hypothesis from repetition, objectness, saliency, proposals, semantics, or pretrained priors before one of the four mechanism families converts that hypothesis into count evidence. Removing manual guidance therefore does not remove target specification; it makes target selection internal and potentially unobservable.

Correspondence variants infer a prototype or repeated pattern and then match or adapt it (e.g., RCC, reference-less CounTR, and zero-shot LOCA). Object-centric variants infer candidate objects or object groups before verification, as in RepRPN-Counter, DAVE, GeCo, ABC Easy as 123, and AFreeCA. In both cases, a target-selection error is upstream of the usual matching or verification error and can survive all later stages.

Semantic variants use language or semantic priors without boxed supports, including ZSC, text-guided DAVE, CLIP-Count, CounTX, GroundingREC, CountGD, and other prompt-based counters; training-free systems such as TFPOC and CountingDINO adapt pretrained grounding or proposal modules without task-specific retraining. Their target hypothesis may be semantically explicit but still underspecified with respect to attributes, relations, or which repeated subset should be counted.

The key reliability distinction is therefore target-selection error versus counting error. When several repetitive or semantically plausible subsets coexist, a reference-less system may select the wrong target yet produce a coherent density map or instance set. Evaluation should report reference-less status as an inference condition and, where possible, diagnose whether failure occurred in target selection, target grounding, or multiplicity estimation rather than attributing all error to the final counter.

# 4 Quantitative evidence and cross-mechanism comparison

Section 3 identifies the computational mechanism; Section 4 asks what can be inferred from published quantitative results. Because protocol heterogeneity is substantial, the detailed comparability limits are stated once in Section 4.1 and referenced elsewhere rather than repeated as a general caveat.

### 4.1 Comparison protocol and limits of reported results

This review does not recompute results or perform a quantitative meta-analysis. Table 4 compiles values reported by heterogeneous studies, including three-exemplar, one-shot, zero-shot, reference-less, text-guided, hybrid, corrected-label, density, detection, and segmentation-oriented settings. Cross-regime or density-versus-instance comparisons should therefore be read as evidence of trade-offs, not causal proof that one mechanism is superior.

*Table 4. Count-level performance of representative FSOC/CAC methods across guidance regimes on FSC-147 and FSCD-147.*

| Method | Dominant mechanism | Guidance form | Evaluation setting | Val MAE / RMSE | Test MAE / RMSE |
| --- | --- | --- | --- | --- | --- |
| **A. Visual-exemplar / reference-based setting** | | | | | |
| FamNet [8] | Correspondence — exemplar matching | Visual exemplar | 3 exemplars | 23.75 / 69.07 | 22.08 / 99.54 |
| CFOCNet [53] | Correspondence — feature interaction | Visual exemplar | 3 exemplars | 21.19 / 61.41 | 22.10 / 112.71 |
| RCAC [54] | Correspondence — learned matching | Visual exemplar | 3 exemplars | 20.54 / 60.78 | 20.21 / 81.86 |
| BMNet+ [40] | Correspondence — learned similarity | Visual exemplar | 3 exemplars | 15.74 / 58.53 | 14.62 / 91.83 |
| SAFECount [41] | Correspondence — similarity-guided refinement | Visual exemplar | 3 exemplars | 15.28 / 47.20 | 14.32 / 85.54 |
| ConCoNet-BMNet [55] | Correspondence — contrastive matching | Positive/negative exemplars | Positive/negative exemplar setting | 15.03 / 57.94 | 14.21 / 91.12 |
| LOCA [14] | Correspondence — adaptive prototype | Visual exemplar | 3-exemplar low-shot setting | 10.24 / 32.56 | 10.79 / 56.97 |

| Method | Dominant mechanism | Guidance form | Evaluation setting | Val MAE / RMSE | Test MAE / RMSE |
| --- | --- | --- | --- | --- | --- |
| SSD [56] | Correspondence — structural/scale-aware matching | Visual exemplar | 3 exemplars | 9.73 / 29.72 | 9.58 / 64.13 |
| CountVers [57] | Correspondence — size-robust matching | Visual exemplar | Size-robust generalized counting | 11.45 / 42.29 | 11.28 / 90.10 |
| CREAM [37] | Correspondence — foreground refinement | Visual exemplar | 3 exemplars | N.R. | 8.91 / 46.20 |
| MAFEA [58] | Correspondence — feature refinement | Visual exemplar | 3 exemplars | N.R. | 9.84 / 56.68 |
| CounTR [16] | Global relational — self/cross-attention | Visual exemplar | Reference-based variant | 13.13 / 49.83 | 11.95 / 91.23 |
| CSTrans [15] | Global relational — correlation-guided attention | Visual exemplar | Correlation-guided Transformer | 18.10 / 58.45 | 16.38 / 93.51 |
| SATCount [51] | Global relational — scale-aware attention | Visual exemplar | Scale-aware Transformer | 12.27 / 45.91 | 10.77 / 61.14 |
| CACViT [59] | Global relational — joint self-attention extract-and-match | Visual exemplar | 3 exemplars | 10.63 / 37.95 | 9.13 / 48.96 |
| GECO2 [36] | Global relational — multi-scale query aggregation | Visual exemplar | Generalized-scale / multi-scale setting | N.R. | 7.64 / 39.39 |
| DAVE [38] | Object-centric — detect and verify | Visual exemplar | FSC-147;3 exemplars; density-based DAVE count | 8.91 / 28.08 | 8.66 / 32.36 |
| GeCo [39] | Object-centric — dense object queries | Visual exemplar | FSCD-147; 3 exemplars; detection-derived count | 9.52 / 43.00 | 7.91 / 54.28 |
| PseCo [11] | Object-centric — segmentation-assisted verification | Visual / point-derived cues | Point–segment–count setting | 15.31 / 68.34 | 13.05 / 112.86 |
| CountDiff [12] | Semantic grounding — diffusion-based attention and target embeddings | Visual exemplar | FSC-147; 3 exemplars; lightweight test-time adaptation | 8.43 / 31.03 | 9.24 / 53.41 |
| CountGD [13] | Semantic grounding and multimodal fusion — exemplar-only mode | Visual exemplar | FSC-147; visual-exemplar-only setting | 7.46 / 29.54 | 8.31 / 91.05 |
| **B. Implicit / reference-less setting** | | | | | |
| RCC [60] | Implicit correspondence / reference-less inference | Implicit/reference-less | Weakly supervised reference-less | 17.49 / 58.81 | 17.12 / 104.53 |
| RepRPN-Counter [61] | Object-centric — proposal-based target discovery | Implicit/reference-less | Exemplar-free Top-5 proposal selection | 29.24 / 98.11 | 26.66 / 129.11 |
| CounTR [16] | Global relational — self-similarity reasoning | Implicit/reference-less | Zero-shot, reference-less variant | 17.40 / 70.33 | 14.12 / 108.01 |
| LOCA [14] | Correspondence — adaptive prototype | Implicit/reference-less | Zero-shot target inference | 17.43 / 54.96 | 16.22 / 103.96 |
| DAVE [38] | Object-centric — detect and verify | Implicit/reference-less | FSC-147; Zero-shot setting | 15.54 / 52.67 | 15.14 / 103.49 |
| GeCo [39] | Object-centric — dense object queries | Implicit/reference-less | FSCD-147; Zero-shot setting | 14.81 / 64.95 | 13.30 / 108.72 |
| **C. Text-guided / open-vocabulary setting** | | | | | |
| CLIP-Count [9] | Semantic grounding — dense vision–language alignment | Text | Text-guided FSC-147 | 18.79 / 61.18 | 17.78 / 106.62 |
| ZSC [62] | Semantic grounding | Text / semantic target | Text-guided zero-shot | 26.93 / 88.63 | 22.09 / 115.17 |
| CounTX [42] | Semantic grounding | Text | FSC-147-D text descriptions | 17.70 / 63.61 | 15.73 / 106.88 |
| CountDiff [12] | Semantic grounding — diffusion-based attention and target embeddings | Text | FSC-147; class-name-guided zero-shot | 15.50 / 54.33 | 14.83 / 103.15 |
| GroundingREC [43] | Semantic grounding — referring-expression localization | Referring expression | REC-style text-guided counting | 10.06 / 58.62 | 10.12 / 107.19 |
| DAVE [38] | Object-centric — text-conditioned detect and verify | Text | FSC-147; Prompt-based DAVE | 15.48 / 52.57 | 14.90 / 103.42 |
| CountGD [13] | Semantic grounding and multimodal fusion — text-only mode | Text | Corrected FSC-147 labels | 12.14 / 47.51 | 12.98 / 98.35* |
| TFPOC [44] | Semantic/prompt-based grounding | Text | Open-world text-guided variant | 47.21 / 127.00 | 24.79 / 137.15 |
| VA-Count [63] | Semantic grounding — exemplar selection | Text-guided exemplar selection | Exemplar-quality filtering | 17.87 / 73.22 | 17.88 / 129.31 |
| **D. Hybrid visual–language setting** | | | | | |
| CountGD [13] | Semantic grounding and multimodal fusion — multimodal fusion | Visual exemplar + text | Corrected FSC-147 labels; text + 3 exemplars | 7.10 / 26.08 | 5.74 / 24.09* |

Note: Dominant-mechanism labels follow the taxonomy in Section 3. N.R. denotes not reported. * denotes CountGD results reported after correction of identified FSC-147 ground-truth labels. Protocol factors that affect comparability include corrected labels, substantial pretraining or foundation backbones, test-time adaptation, detection/segmentation outputs, text or hybrid guidance, and zero-shot/reference-less evaluation. Results should be read as protocol-conditioned evidence, not as a universal ranking.

## 4.2 Performance patterns under comparable guidance regimes

Within visual-exemplar regimes, later systems often report lower error when correspondence is combined with refined target representations, global reasoning, or object-centric outputs, although backbone and protocol changes confound attribution. DAVE and GeCo show that explicit instance prediction can be competitive with density integration. Text-guided methods add semantic flexibility but do not automatically match the count faithfulness of strong exemplar-conditioned systems; CountGD's hybrid results suggest value in combining semantic and scene-specific visual evidence, but its corrected-label and multimodal protocol should be interpreted separately.

## 4.3 What drives performance beyond MAE/RMSE?

Aggregate MAE/RMSE hides four mechanism-level trade-offs.

### 4.3.1 Target specificity versus target coverage

Target specificity must be balanced against coverage. Narrow exemplar representations suppress distractors but may miss pose, scale, or appearance variation; broader representations can activate related non-targets. SAFECount and CREAM refine matched features and suppress background, LOCA adapts prototypes to the query, and DAVE separates high-recall proposal generation from verification. These designs address the same precision-coverage tension at different stages of the pipeline.

### 4.3.2 Local evidence versus global relational evidence

Local correspondence provides strong target specificity, whereas global attention can integrate repeated evidence across scale and distance. The benefit is broader context; the risk is long-range propagation of false activations. The relevant trade-off is therefore localized target evidence versus global evidence propagation, not simply convolution versus Transformer.

### 4.3.3 Continuous density evidence versus discrete instance evidence

Density maps tolerate uncertain object boundaries and are effective in crowded scenes, but their errors are difficult to decompose into false positives and missed instances. Detection- and segmentation-oriented outputs expose explicit candidates, enabling verification and downstream measurement, but make instance separation itself part of the task. DAVE and GeCo illustrate this shift. Density and object-centric outputs should thus be compared as different error representations, with complementary strengths in dense-scene fidelity and auditability.

### 4.3.4 Appearance grounding versus semantic grounding

Visual exemplars provide scene-specific appearance but limited explicit semantics; language states category or attributes but not their exact appearance in the current scene. CLIP-Count demonstrates dense text-image counting, while CountGD combines text and exemplars. Hybrid guidance can capture both sources but creates a consistency problem when modalities imply different target sets, motivating evaluation under reinforcing, restrictive, ambiguous, and conflicting prompts.

## 4.4 Supervision and output representation

Supervision determines which error is optimized. Classical FSOC commonly converts center annotations into density targets, providing dense supervision without complete boxes or masks, but Gaussian construction imposes assumptions about scale and spatial shape. CREAM's scale-adaptive density targets illustrate that this surrogate matters.

Object-centric systems expose the alternative. GeCo directly optimizes localization-oriented objectives rather than only matching Gaussian center fields. Output representations can therefore be viewed as increasing in explicitness from scalar count to density/response map, centers or boxes, and instance masks. More explicit outputs improve diagnosis and downstream use but impose stronger localization and separation requirements; when available, localization or detection metrics should accompany MAE/RMSE.

## 4.5 Pretraining, adaptation, and computational burden

### 4.5.1 Inherent computational complexity across mechanism families

Computational cost depends on the entire inference pipeline. After backbone extraction, support-query correspondence is roughly proportional to exemplar number and spatial feature size; iterative prototype refinement multiplies part of that cost. Full self-attention grows quadratically with image-token count, while cross-attention scales with target and image tokens, making resolution important for small objects. Object-centric pipelines shift cost toward candidate generation, query decoding, verification, and sometimes mask prediction.

Semantic and multimodal systems additionally inherit the latency, memory, and external dependencies of vision-language encoders, open-vocabulary detectors, segmentation models, diffusion representations, or MLLM-style components. Parameter count alone can therefore misrepresent practical cost.

Efficiency reporting should include, where applicable, backbone and input resolution, parameters and FLOPs/MACs, numerical precision, prompt/exemplar encoding, adaptation iterations, candidate and mask processing, external model calls, latency, peak memory, batch size, and hardware. This review does not re-benchmark methods on common hardware. Supplementary Table S3 therefore separates native/official computational reporting from cross-method measurements performed by another study, retains unavailable fields as N.R., and avoids merging runtimes obtained under different resolution, hardware, tiling, or external-module settings.

## 4.6 Cross-mechanism trade-offs and remaining evidence gaps

Cross-mechanism differences locate error and cost differently: correspondence concentrates risk in support matching; adaptation adds feedback stability; global reasoning adds evidence propagation; object-centric prediction adds proposal and separation stages; semantic grounding adds target-definition uncertainty. Table 5 records structural and protocol attributes rather than ranking families. The key question is which target-to-count transformation fails under support variation, scale, clutter, overlap, or semantic ambiguity; Section 5 organizes the evidence around this question.

*Table 5. Cross-mechanism technical and protocol comparison of representative FSOC/CAC methods.*

| Method | Dominant mechanism | Guidance form | Main interaction | Training / supervision | Output representation | Target flexibility | Cost reporting | Characteristic vulnerability |
|---|---|---|---|---|---|---|---|---|
| FamNet [8] (N) | Correspondence — exemplar matching | Visual exemplar | Exemplar-conditioned multi-scale support–query matching | Exemplar boxes and density-map supervision | Density map | Exemplar-defined unseen categories | Partial | Strong dependence on exemplar representativeness; scale and appearance mismatch |
| CFOCNet [53] (N) | Correspondence — feature interaction | Visual exemplar | Support–query comparison with scale-aware feature fusion | Exemplar-conditioned density supervision | Density map | Exemplar-defined unseen categories | N.R. | Background leakage and scale mismatch |
| RCAC [54] (N) | Correspondence — robust learned matching | Visual exemplar | Support–query matching designed for intra-class variation | Supervised exemplar-conditioned counting | Density / count response | Exemplar-defined unseen categories | Partial | Large intra-class appearance variation and ambiguous matches |
| BMNet+ [40] (N) | Correspondence — learned similarity | Visual exemplar | Learned bilinear/similarity-based support–query relation | Density/count supervision with learned matching | Density map | Exemplar-defined unseen categories | Partial | Similar distractors and support-dependent matching ambiguity |
| SAFECount [41] (N) | Correspondence — similarity-guided refinement | Visual exemplar | Similarity comparison followed by support-guided query feature enhancement | Exemplar-conditioned density-map supervision | Density map | Exemplar-defined unseen categories | Partial | Incorrect similarity can reinforce contaminated supports or distractor regions |
| ConCoNet-BMNet [55] (N) | Correspondence — contrastive matching | Positive and negative visual exemplars | Positive–negative support contrast with query matching | Density learning with positive/negative exemplar information | Density map | Exemplar-defined unseen categories | N.R. | Dependence on informative negative exemplars and negative-sample quality |
| SSD [56] (N) | Correspondence — spatial similarity modeling | Visual exemplar | Spatial similarity distribution between exemplar and query features | Exemplar-conditioned density supervision | Density map | Exemplar-defined unseen categories | Partial | Spatial mismatch and dense repetitive clutter |
| CountVers [57] (N) | Correspondence — size-robust matching | Visual exemplar | Channel- and spatial-wise correlation under object-size variation | Supervised generalized counting | Density / count response | Exemplar-defined unseen categories | Partial | Extreme object-scale variation and atypical exemplar size |
| CREAM [37] (N) | Correspondence — foreground refinement | Visual exemplar | Cross-exemplar refinement and target-conditioned query refinement | Adaptive density-map supervision | Density map | Exemplar-defined unseen categories | Partial | Depends on sufficiently consistent shared foreground information among exemplars |
| MAFEA [58] (N) | Correspondence — mutually aware refinement | Visual exemplar | Mutually aware support–query feature interaction | Exemplar-conditioned density supervision | Density map | Exemplar-defined unseen categories | Partial | Severe appearance variation and foreground–background confusion |
| LOCA [14] (N) | Correspondence — adaptive prototype | Visual exemplar / implicit reference-less | Iterative prototype refinement using exemplar shape, appearance, and query evidence | Density supervision with iterative prototype adaptation | Density map | Exemplar-defined and zero-shot generalized categories | Partial | Incorrect early query evidence can cause prototype drift |
| CounTR [16] (N) | Global relational — self/cross-attention | Visual exemplar | Image self-attention with exemplar-conditioned token interaction | Density/count supervision with self-supervised visual pretraining | Density map | Exemplar-defined unseen categories | Partial | Repetitive non-target structures may attract global attention |
| CounTR [16] (N) | Global relational — self-similarity reasoning | Implicit/reference-less | Image-wide token interaction without manually supplied exemplars | Density/count supervision with self-supervised visual pretraining | Density map | Reference-less generalized counting | Partial | Ambiguous target selection when several repetitive structures coexist |
| CSTrans [15] (N) | Global relational — correlation-guided attention | Visual exemplar | Correlation-guided self-activation followed by Transformer reasoning | Supervised density/count learning | Density map | Exemplar-defined unseen categories | Partial | Incorrect correlation priors can still bias global attention |
| SATCount [51] (N) | Global relational — scale-aware attention | Visual exemplar | Scale-aware Transformer interaction and similarity fusion | Supervised class-agnostic counting | Density / count response | Exemplar-defined unseen categories | Partial | Small-object ambiguity and severe scale variation |
| CACViT [59] (N) | Global relational — joint extract-and-match self-attention | Visual exemplar | Joint query–exemplar token processing in a pretrained ViT, with self-attention simultaneously performing feature extraction and matching | Supervised density-map learning with MAE-pretrained ViT features | Density map | Exemplar-defined unseen categories | Partial | Sensitivity to exemplar scale/aspect-ratio mismatch and loss of count-magnitude information under normalized attention |
| GECO2 [36] (N) | Global relational — multi-scale query aggregation | Visual exemplar | Gradual aggregation of dense multi-scale query information | Supervised generalized-scale counting | Dense query / density response | Exemplar-defined unseen categories | Detailed in [36] | Residual errors can arise when exemplar-defined scale/appearance prototypes do not represent target variation; reported efficiency is tied to the fixed-resolution multi-scale-query pipeline. |
| DAVE [38] (A) | Object-centric — detect and verify | Visual exemplar / text / implicit reference-less | High-recall candidate generation followed by appearance-based verification and rejection | Density/localization learning with candidate-level verification | Verified detections + corrected density/count | Visual, text-prompt, and no-exemplar operation | Partial | Candidate misses limit detection completeness, while verification/clustering errors may retain false positives or reject valid targets; density-based count correction can partly compensate for missed detections. |
| GeCo [39] (A) | Object-centric — dense object-query reasoning | Visual exemplar / implicit reference-less | Prototype generalization followed by dense object-query decoding | Direct dense-detection counting loss with hard-negative mining | Detection + segmentation + count | Few-/zero-shot generalized categories | Partial | Explicit instance separation remains difficult under extreme crowding or severe overlap |
| PseCo [11] (A) | Object-centric — segmentation-assisted verification | Visual / point-derived cues | Coordinate-guided segmentation followed by pretrained-feature verification | Point/segment/count-oriented learning with segmentation and pretrained visual features | Points / segments / count | Exemplar-/proposal-conditioned generalized counting | Partial | Segmentation errors and missed small objects propagate to the final count |
| RCC [60] (N) | Implicit correspondence / reference-less discovery | Implicit/reference-less | Weakly supervised discovery of repeated/countable image structure | Weak supervision | Count / activation response | Reference-less generalized counting | N.R. | Ambiguous selection of the dominant countable object |
| RepRPN-Counter [61] (N) | Object-centric — proposal-based target discovery | Implicit/reference-less | Repetitive-region proposal generation, repetition scoring, and Top-5 candidate selection | Exemplar-free class-agnostic learning | Proposal / density / count response | Reference-less generalized counting | N.R. | Repetitive non-target regions may be selected as pseudo-exemplars, causing target-selection and count errors |
| ABC [64] (N) | Implicit/reference-less — blind multi-class counting | Implicit/reference-less | Internal discovery and separation of multiple countable categories | Exemplar-free multi-class learning | Count response | Reference-less multi-class counting | N.R. | Weak target separation and ambiguity among multiple object groups |
| AFreeCA [65] (N) | Implicit/reference-less — annotation-free counting | Implicit/reference-less | Annotation-free generation of countable-object evidence | Annotation-free learning | Count / spatial response | Annotation-free generalized counting | N.R. | Weak spatial grounding and uncertainty about the intended target |
| CLIP-Count [9] (F) | Semantic grounding — dense vision–language alignment | Text | Hierarchical dense patch–text interaction | Patch–text contrastive learning with density supervision | Density map | Text open-vocabulary | Partial | Semantic relevance does not guarantee instance multiplicity; prompt ambiguity |
| ZSC [62] (N) | Semantic grounding — semantic prototype selection | Text / semantic target | Semantic target representation with pseudo-/selected visual evidence | Zero-shot text-guided counting | Count response | Text open-vocabulary | Partial | Incorrect pseudo-exemplar or semantic target selection |
| CounTX [42] (N) | Semantic grounding — text-conditioned relational counting | Text | Text-conditioned image interaction and counting | Text–image supervision using FSC-147-D descriptions | Density / count response | Text open-vocabulary | N.R. | Phrase ambiguity and semantic–visual mismatch |
| GroundingREC [43] (F) | Semantic grounding — referring-expression localization | Referring expression | Language-conditioned open-vocabulary grounding followed by counting | Referring-expression supervision using REC-style annotations | Detection / count response | Referring-expression open-vocabulary | N.R. | Attribute, relation, or referring-expression confusion |
| TFPOC [44] (F) | Semantic grounding — training-free prompt conditioning | Text | Training-free prompt-conditioned target localization/counting | Training-free inference with pretrained representations | Count response | Text open-vocabulary | Partial | Weak local verification and prompt instability |
| VA-Count [63] (F) | Semantic grounding — exemplar-quality selection | Text-guided visual selection | Text-guided exemplar enhancement, filtering, and subsequent counting | Zero-shot counting using automatically selected visual evidence | Count response | Text-guided zero-shot counting | Partial | Incorrect exemplar filtering and semantic mismatch |
| CountGD [13] (A) | Semantic grounding and multimodal fusion — open-vocabulary fusion | Text / visual exemplar / hybrid | Text–exemplar self-attention followed by image cross-attention | GroundingDINO initialization with counting-specific multimodal training | Localized detections / confidence scores + enumerated count | Text-only, exemplar-only, and hybrid open-vocabulary | Partial | Prompt ambiguity, text–exemplar conflict, and count errors for dense/small instances |
| CountDiff [12] (F) | Semantic grounding — diffusion-based attention and target embeddings | Visual exemplar / text | Object-specific and object-agnostic embeddings condition diffusion cross-/self-attention evidence | Density-map supervision with frozen pretrained diffusion model; lightweight few-shot test-time embedding adaptation | Density map | Few-shot exemplar-defined and class-name-guided zero-shot categories | Partial | Dependence on the quality of diffusion-derived attention and target embeddings; few-shot performance also depends on exemplar-derived target representation |
| CountingDINO [66] (A) | Implicit/reference-less — pretrained self-similarity/objectness | Implicit/reference-less | DINO/self-supervised feature matching and objectness discovery | Training-free pipeline using pretrained self-supervised visual features | Count / response representation | Reference-less generalized counting | Partial | Objectness ambiguity and weak semantic target discrimination |

Note: N.R. denotes not reported. Method markers: (N) = native counting method; (A) = adapted detection/segmentation/grounding/foundation-to-count pipeline; (F) = foundation- or prompt-assisted method with counting-specific adaptation. “Partial” means that some efficiency attribute is reported, but not a standardized full-pipeline cost profile.

# 5 Reliability evidence and mechanism-linked failure analysis

Reliability in FSOC/CAC concerns the stability of the full target-to-count chain, not only the final regressor. Atypical supports or prompts can change the target representation; scene shift can corrupt target-image interaction; dense overlap can destroy multiplicity; and a well-grounded semantic concept can still be mis-enumerated. The useful question is therefore where a perturbation enters the chain and how far its error propagates.

This review introduces no new perturbation experiment, robustness benchmark, or synthetic ranking. We separate source-reported observations from partial mechanism evidence and untested hypotheses, guided by broader work on distribution shift and predictive uncertainty [67-69]. Supplementary Table S2 records the source-specific basis for the main reliability claims and the comparability limits of each piece of evidence.

## 5.1 Evidence boundary and source-reported robustness evidence

Existing studies expose different slices of the failure space rather than a common robustness protocol. CREAM explicitly treats exemplar/query background contamination and reports failure cases in foreground weighting [37]; DAVE analyzes false positives from other object classes and introduces verification to remove outliers [38]; CountGD studies reinforcing and restrictive interactions between text and visual exemplars [13]; and GECO2 reports a scale-focused comparison with ad-hoc upscaling/tiling disabled [36]. FSC-147 and FSCD-147 remain central resources [8,20], while FSC-147-D supports language-guided analysis [42].

These observations are heterogeneous in intervention, output representation, hardware, and metric. A component ablation is not equivalent to a corrupted-support test; cross-dataset transfer mixes several shifts; and prompt studies can conflate target definition with enumeration. We therefore use evidence levels to state how directly a reported result supports a mechanism-linked failure claim, not to score robustness.

## 5.2 Failure propagation across the target-to-count chain

At the target-representation stage, support contamination changes z before any query location is evaluated, while prototype adaptation can feed early matching errors back into z. Correspondence errors can therefore become image-wide bias even though matching is local. Global relational methods introduce a different propagation path: once a false target response enters scene-wide attention or query aggregation, it can influence distant evidence. Diagnostics should distinguish representation error from propagation error—for example through support perturbation, prototype movement, similarity concentration, or attention/query response analysis [14-16,37,41].

Object-centric pipelines expose a staged error chain of proposal recall → verification precision → instance separation → count. DAVE and GeCo make these stages more observable [38,39], while segmentation-assisted systems add mask quality as another potential bottleneck [11]. Semantic/multimodal pipelines add an earlier stage: target definition → grounding → enumeration. CountGD's modality-interaction study demonstrates that text and exemplars can change the effective target set before counting begins [13]; CLIP-Count illustrates that dense semantic compatibility still needs count-specific spatial decomposition [9].

## 5.3 Evaluation priorities derived from mechanism assumptions

First, target-specification sensitivity should be separated from scene robustness. Exemplar choice, crop contamination, scale, pose, visibility, prompt paraphrase, and text-exemplar agreement directly perturb the target representation; reporting only the final MAE cannot show whether degradation arose before image interaction.

Second, scene stress should be decomposed by the evidence representation it threatens. Scale and viewpoint test target-image correspondence; repetitive distractors test false-evidence propagation; crowding and occlusion test whether multiplicity survives local overlap; and acquisition/domain shift tests whether grounding and calibration remain valid. Output-specific diagnostics—candidate recall/precision, merge/split errors, mask quality, prototype displacement, or response concentration—are more informative than one aggregate robustness number.

Third, semantic and multimodal evaluation should distinguish category, attribute, relational, restrictive, paraphrased, and conflicting prompts [13,70]. The diagnostic question is whether the prompt changed the intended target set, whether grounding failed for a correctly specified set, or whether enumeration failed after successful grounding. These are different failure classes even when they yield the same count error.

Finally, reliability reporting should include tail behavior and selective risk, not only mean error. Error distributions, exceedance rates, confidence-error calibration, and abstention/verification curves can reveal rare severe miscounts that average MAE/RMSE hides. Table 6 summarizes mechanism-linked concerns; Supplementary Table S2 documents the evidence basis behind the symbols.

The evidence categories in Table 6 indicate the directness of current support for each failure claim. They do not imply that one mechanism is more robust than another, because the underlying studies use different interventions and protocols.

*Table 6. Mechanism-linked reliability concerns, current evidence status, and evaluation priorities.*

| Mechanism family / subtype | Mechanism-dependent concern | Why degradation may occur | Evidence level and current basis | Possible future evaluation |
| --- | --- | --- | --- | --- |
| Correspondence-driven — fixed/refined support | Support contamination and exemplar bias | Target conditioning depends directly on the representativeness and foreground purity of the supplied exemplars | ● CREAM [37] directly identifies background contamination, provides module analysis, and reports qualitative weighting failures; SAFECount [41] provides mechanism/component evidence for similarity-guided enhancement. | Controlled crop displacement, added background, blur, scale mismatch, partial occlusion, and atypical exemplar selection |
| Correspondence-driven — adaptive prototype | Prototype drift | Query-derived evidence used during refinement may introduce distractor information into the target representation | ◐ LOCA [14] demonstrates the benefit of query-adaptive prototype refinement, but controlled corrupted-support and prototype-drift stress tests remain limited. | Misleading supports, semantically similar distractors, corrupted initial matches, and analysis of prototype change across refinement iterations |
| Global relational / query-based | Distractor propagation through global interaction | Long-range attention or query aggregation can propagate responses from repetitive but non-target structures | ◐ CounTR [16] and CSTrans [15] motivate and evaluate global/correlation-guided interaction, but standardized tests with controlled non-target repetition are not reported. | Controlled repetitive distractors, clutter level, density variation, scale variation, and attention-response analysis under target-conflicting repetition |
| Object-centric localization / verification | Candidate-generation error, verification error, and instance-separation failure | Errors can arise during proposal generation, candidate verification, dense decoding, or separation of overlapping instances | ● DAVE [38] explicitly analyzes false positives from other object classes and verifies candidates; GeCo [39] exposes detection/segmentation errors at the instance level. | Recall–precision decomposition, missed-candidate analysis, verification error analysis, and controlled crowding/occlusion tests |
| Semantic grounding and multimodal fusion | Prompt/modality interaction sensitivity and semantic–enumeration gap | The intended target may be underspecified, semantically broad, or inconsistently defined by text and visual exemplars | ● CountGD [13] directly studies reinforcing/restrictive text–exemplar interactions; CLIP-Count [9] supports the semantic-grounding-to-counting distinction, although standardized prompt perturbation remains limited. | Synonym and attribute variation, referring expressions, restrictive prompts, hard semantic distractors, and text–exemplar agreement/conflict conditions |

Note: Evidence levels indicate the basis of the claim: ● = failure, degradation, controlled stress result, or mechanism-specific interaction/ablation directly reported by a source study; ◐ = partial empirical support but no controlled test of the stated failure; ○ = mechanism-derived hypothesis requiring

controlled study. Symbols are evidence-status labels, not robustness scores. Source-specific details and limitations are provided in Supplementary Table S2.

A useful reliability claim should state the perturbation or variation, the affected stage in the target-to-count chain, the diagnostic metric, and the evidence type. This makes it possible to distinguish an observed failure from an ablation-based indication or a plausible deployment risk.

The largest evidence gap is controlled cross-mechanism diagnosis under the same target and scene interventions. Such studies would test whether mitigation at one stage—foreground purification, prototype stabilization, constrained global interaction, candidate verification, or multimodal consistency—actually reduces downstream count risk rather than merely improving average benchmark error.

# 6 Deployment-oriented perspectives and research priorities

Deployment converts mechanism assumptions into system requirements. A counter is not only asked to produce $\hat{c}$; it must also specify the target at acceptable cost, expose enough evidence to diagnose failure, operate within resource constraints, and support intervention when confidence is inadequate.

Because no standardized suite jointly controls task, hardware, target-specification effort, latency, and failure cost, we do not rank methods for deployment.

## 6.1 From counting accuracy to system utility

The evaluation unit is the conditional perception system: target specification → grounding → count evidence → numerical estimate → reliability assessment → intervention. Deployment utility therefore combines target-specification cost, count faithfulness, compute, auditability, uncertainty, and recovery from failure; MAE alone is insufficient.

Application constraints vary across ecology/UAV monitoring, traffic, microscopy, and inspection/logistics; Supplementary Table S4 retains representative source-linked examples [71–76]. The shared systems question is when the available spatial or instance evidence is sufficient for automatic acceptance versus escalation.

Mechanism-to-deployment mapping follows from Section 3. Correspondence is attractive when reliable exemplars are cheap, but interfaces should expose support quality. Global relational reasoning benefits context-heavy scenes but can propagate false evidence and increase compute. Object-centric outputs support direct correction of misses and false positives; density outputs remain useful in severe crowding. Semantic/multimodal grounding lowers reconfiguration cost but should expose the effective target set when prompts and exemplars disagree.

These trade-offs favor modular handoffs: grounding can be checked before enumeration, density evidence can trigger instance-level verification, and explicit candidates can be reviewed selectively. Such decomposition preserves diagnostic signals that a scalar count hides.

## 6.2 Uncertainty, selective prediction, and human oversight

Human input is already embedded in FSOC/CAC through exemplars, prompts, and corrections. A deployable pipeline should expose intermediate evidence, estimate stage-appropriate risk, and route uncertain cases to clarification or selective verification (Fig. 4).

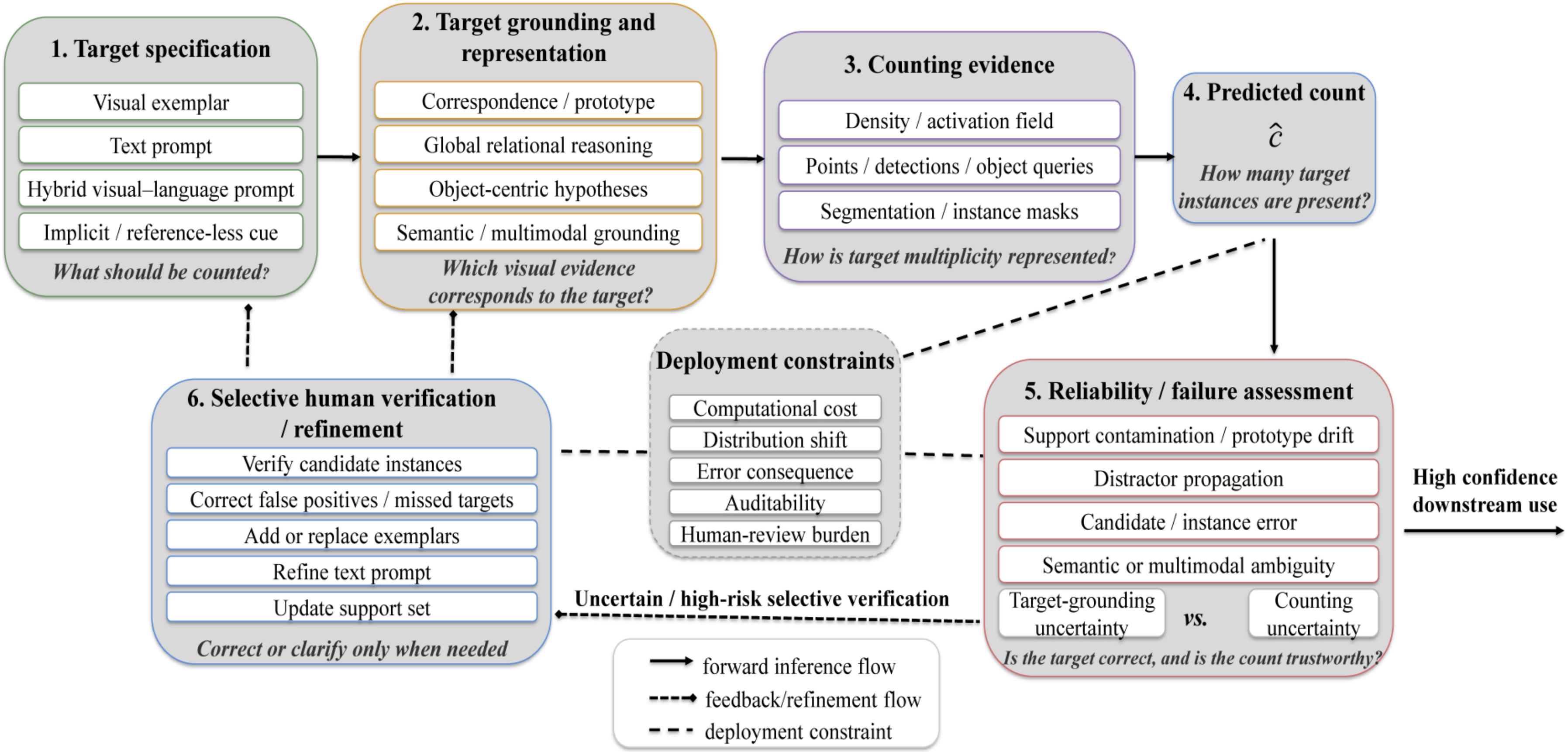

*Fig. 4. Closed-loop system perspective for reliable open-world FSOC/CAC.*

Because systems often output a point count despite richer internal evidence, reliability signals should separate target-definition/grounding uncertainty, instance or density-evidence uncertainty, aggregation/count uncertainty, and distribution shift; each calls for a different corrective action.

FSOC/CAC-specific calibration remains immature. Density models can use response instability or exemplar variation; object-centric systems expose candidate, box, mask, or verification scores [11,38,39]; multimodal systems can measure prompt sensitivity or text-exemplar agreement [13]. Such signals require calibration against counting error under the relevant guidance regime [69].

Selective prediction matters more than a particular uncertainty estimator: risk estimates should decide when to request another exemplar, clarify a prompt, inspect candidates, or abstain. Evaluation should therefore report the error–review trade-off rather than confidence values alone.

Evidence representation determines what can be corrected: density maps support spatial inspection, detections/masks support candidate editing, and multimodal systems support prompt or exemplar refinement. Routine cases can remain automated while failures are escalated before their evidence is collapsed to a scalar count.

### 6.3 Mechanism-derived research priorities

First, reliability evaluation should become stage-aware and standardized: report target-specification variation, output-specific diagnostics, calibration/selective risk, and full-pipeline computational context alongside count error. This would make mechanism claims testable without forcing a universal leaderboard.

Second, hybrid density-instance representations deserve direct study. Density evidence preserves continuous mass in crowded regions, while explicit instances support verification, correction, and downstream measurement. A principled handoff between them could retain count fidelity while localizing the source of error.

Third, semantic grounding and foundation components should be treated as hypothesis generators whose target set and multiplicity are subsequently verified. For open-world systems, interaction is part of the algorithm: clarification, exemplar refresh, selective candidate review, and abstention can be mechanism-aware responses to uncertainty [13,52,77].

The common design principle is functional decomposition: use each mechanism where its assumptions are strongest, retain intermediate evidence, and make uncertainty actionable. Open-world counting becomes controllable when target definition, evidence formation, multiplicity representation, and numerical decoding can be inspected or corrected separately.

This perspective deliberately shifts deployment discussion away from application catalogues and toward mechanism interfaces. Supplementary Table S4 preserves representative domain constraints; the main research problem is how to keep those interfaces auditable under changing targets and scenes.

# 7 Conclusion

FSOC and CAC are evolving from benchmark tasks toward open-world conditional numerical perception. The central technical problem is not only to recognize a requested target, but to preserve its multiplicity through a sequence of representation, interaction, evidence formation, and decoding operations—and to identify which operation failed when the number is wrong.

The two-axis framework separates how the target is specified from how it is counted. Its main mechanism-level finding is that the four families place target identity and multiplicity in different computational objects: support-conditioned response fields, globally interacting tokens/queries, explicit instance hypotheses, or semantically grounded evidence that still requires enumeration. This explains why the same guidance can fail differently across mechanisms and why architecture labels alone are weak predictors of reliability.

Published accuracy remains protocol-conditioned (Section 4.1), while current reliability and efficiency evidence is heterogeneous rather than benchmark-standardized. Progress therefore requires more than lower average error: mechanisms should expose count evidence, separate target-definition from multiplicity errors, calibrate selective risk, and report full-pipeline computational context. The Supplementary Material makes the evidence boundary explicit by documenting the literature search, source-reported robustness observations, computational reporting, and deployment examples without introducing new experiments.

## 7.1 Limitations of this survey

This survey is a structured narrative synthesis rather than a bibliometric census or meta-analysis, and it introduces no new counting, robustness, or efficiency experiments. The literature cut-off is July 2026; rapidly evolving foundation-assisted and training-free approaches may therefore appear after the review window. Mechanism comparisons are analytical interpretations of heterogeneous published evidence, not causal estimates of family superiority. The preserved search record does not support a complete PRISMA-style flow count, so no identification or exclusion totals are reconstructed beyond explicitly recorded database-specific counts (Supplementary Section S1).

Within these limits, the mechanism-driven view provides a falsifiable organizing principle: a reliable system should make clear what variable defines the target, where multiplicity is represented, how evidence is aggregated, what diagnostic signal exposes failure, and what intervention is available before the numerical output is trusted.

# Funding

This work was supported by the Integrated-Circuit and Artificial-Intelligence Industry-Education Integration Innovation Consortium under Project No. CJRH2025102. The funding organization had no role in the study design, literature selection, analysis and interpretation, manuscript preparation, or the decision to submit the article for publication.

# CRediT authorship contribution statement

Conceptualization: Gang Lyu; Methodology: Gang Lyu, Kai Jiang; Investigation: Gang Lyu, Kai Jiang, Qiang Chen; Writing – original draft: Gang Lyu; Writing – review and editing: Kai Jiang, Qiang Chen; Supervision: Gang Lyu; Funding acquisition: Qiang Chen. All authors read and approved the final manuscript.

# Declaration of competing interest

The authors declare that they have no known competing financial interests or personal relationships that could have appeared to influence the work reported in this paper.

# Data availability

No new datasets were generated during the current study. All datasets, benchmarks, and results discussed in this review are reported within the cited original publications.

# Declaration of generative AI and AI-assisted technologies in the manuscript preparation process

During the preparation of this work, the authors used DeepSeek for language editing, readability improvement, and editorial formatting. After using this tool/service, the authors reviewed and edited the content as needed and take full responsibility for the content of the published article. No generative AI was used to generate figures, images, or core scientific data.